\documentclass[11pt]{article}
\usepackage[preprint]{acl}
\usepackage{graphicx}

\usepackage{fontspec}
\newfontfamily\zhfont[Path=fonts/, Scale=0.962216]{NotoSerifCJKsc-Regular-subset.otf}
\newcommand{\zh}[1]{{\zhfont #1}}
\newfontfamily\notoserif{NotoSerif-Regular.ttf}
\newfontfamily\hebrfont[Path=fonts/, Script=Hebrew]{NotoSansHebrew-Regular.ttf}
\newfontfamily\arabfont[Path=fonts/, Script=Arabic]{NotoNaskhArabic-Regular.ttf}
\newfontfamily\devafont[Path=fonts/, Script=Devanagari]{NotoSansDevanagari-Regular.ttf}
\newfontfamily\bengfont[Path=fonts/, Script=Bengali]{NotoSansBengali-Regular.ttf}
\newfontfamily\thaifont[Path=fonts/, Script=Thai]{NotoSansThai-Regular.ttf}
\providecommand{\zhfont}{}\providecommand{\notoserif}{}\providecommand{\hebrfont}{}
\providecommand{\arabfont}{}\providecommand{\devafont}{}\providecommand{\bengfont}{}
\providecommand{\thaifont}{}
\let\korfont\zhfont
\let\extbfont\zhfont
\ifdefined\XeTeXrevision
\newcommand{\emo}[2]{\raisebox{-0.2467em}{\includegraphics[height=1.17em]{emoji/#2.png}}}
\else
\newcommand{\emo}[2]{\includegraphics[height=1em]{emoji/#2.png}}
\fi
\newcommand{\emoji}[1]{\emo{}{#1}}

\newcommand{\ex}{\hspace{0.35em}}

\usepackage{latexsym}
\usepackage{microtype}
\usepackage{booktabs}
\usepackage{xcolor}
\usepackage{colortbl}

\usepackage{multirow}

\newcommand{\tofubox}{%
  \kern0.06em
  {\setlength{\fboxsep}{0pt}\setlength{\fboxrule}{0.12em}%
   \fbox{\rule{0pt}{0.66em}\hspace{0.40em}}}%
  \kern0.06em}

\usepackage{amssymb}

\newcommand{\tool}{\textsc{Tofu}}

\newcommand{\yes}{\checkmark}
\newcommand{\no}{\textcolor{gray!70}{--}}
  
\title{T\tofubox FU: \underline{T}okens \underline{o}r \underline{F}ragments of \underline{U}TF-8? \\ Inspecting Tokenizer Vocabularies at the Byte Level}

\author{
  \textbf{Junhong Liang}\textsuperscript{1}\quad
  \textbf{Ethan Pan}\textsuperscript{2}\quad
  \textbf{Yizhan Huang}\textsuperscript{3}\quad
  \textbf{Sanhanat Sivapiromrat}\textsuperscript{4}\\
  \bfseries
  \textbf{Fajri Koto}\textsuperscript{1,4}\quad
  \textbf{Ej Zhou}\textsuperscript{4}
  \\
  \textsuperscript{1}MBZUAI\quad
  \textsuperscript{2}University of California, Berkeley\quad \\
  \textsuperscript{3}The Chinese University of Hong Kong\quad
  \textsuperscript{4}University of Cambridge
  \\
  \texttt{junhong.liang@mbzuai.ac.ae}\quad
  \texttt{yz926@cam.ac.uk} 
    \\[4pt]
  Website: \url{https://tofu-tokenizer-map.github.io/} \\
  Demo Video: \url{https://tofu-tokenizer-map.github.io/video}
}
\begin{document}
\maketitle

\begin{abstract}
Byte-level tokenizers can encode any string, but they store only some
characters as whole tokens and spell the rest with fragments of their UTF-8
bytes. Which characters are stored whole is a property of the vocabulary that
existing tools, built around segmenting a given text, do not show. We present
\tool{}, an open-source browser tool that lays out each Unicode block by its
UTF-8 byte structure and shows, for every character, whether a tokenizer
stores it whole and, if not, how it is split. Applying it to eight widely
used tokenizers, we find that coverage follows language priorities more than
vocabulary size, and that it separates vocabularies that add to the extra
bytes UTF-8 gives to non-Latin scripts from those that absorb them. The byte view also
shows that Unicode order decides which Han characters share a byte prefix,
and reordering the block gives small gains for small byte-level language
models.\footnote{Our code is available at \url{https://github.com/tofu-tokenizer-map/tofu-tokenizer-map.github.io}.}
\end{abstract}

\section{Introduction}
\label{sec:intro}
Tokenization is the first step of language model pipelines, converting raw
text into a sequence of tokens drawn from a fixed vocabulary. Most modern LLMs
rely on byte-level BPE (\textit{BBPE})~\citep{sennrich-etal-2016-neural,
radford2019language, wang2019neuralmachinetranslationbytelevel}, yet prior work
has revealed several defects with this strategy: vocabularies are biased
toward dominant languages such as English, inflating token
counts~\citep{petrov2023language} and API
costs~\citep{ahia-etal-2023-languages, occhini2026artificial} for other
languages, 
and even introducing under-trained
``glitch'' tokens~\citep{land-bartolo-2024-fishing}.

One major gap in tokenizer evaluation is that existing studies measure
tokenizers on corpora, through token counts or the segmentation of a
given text. In this paper, we ask a question about the vocabulary itself,
at the byte level: which characters of a script does a vocabulary
contain as whole tokens, and how are the others split?

The question follows from how BBPE works. BBPE first
encodes text as UTF-8 bytes, where one character takes one to four bytes, and iteratively merges frequent adjacent byte pairs from its training data into
vocabulary entries. While this guarantees that any string can be encoded without unknown tokens, characters from rarer scripts or symbol sets are left as incomplete \textit{byte fragments} that carry no meaning on their own.
\begin{figure}[t]
  \centering
  \includegraphics[width=\columnwidth]{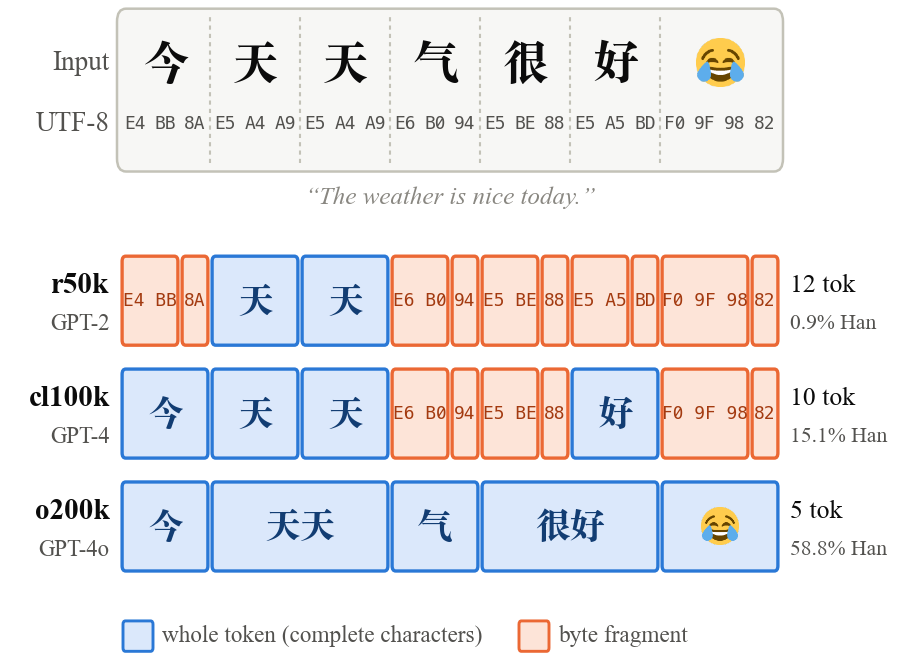}
  \caption{The sentence \zh{今天天气很好}\emo{joy}{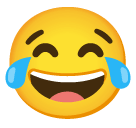} (``The weather is
  nice today'') under three OpenAI tokenizers. Boxes are drawn on the UTF-8
  byte axis: blue tokens are complete characters and orange tokens are byte
  fragments labeled with their bytes. Right: tokens for this sentence, and the
  share of the 3,500 common Han characters stored as whole tokens.}
  \label{fig:teaser}
\end{figure}

The answer matters for both efficiency and fairness. Figure~\ref{fig:teaser} illustrates this with a sample sentence \zh{今天天气很好}\emo{joy}{1f602} (``The weather is nice today'').
r50k, the tokenizer of GPT-2, turns it into 12 tokens, of which only the two
copies of \zh{天} are complete characters. cl100k (GPT-4) still splits \zh{气},
\zh{很}, and the emoji, while o200k (GPT-4o) encodes every character whole and
needs only five tokens.

To this end, we present \tool{}\footnote{In the title, the name \tool{} is visualized as T\tofubox{}FU, where
the empty box is what a font shows for a missing glyph.}, an open-source, browser-based tool that
answers this question directly from the vocabulary. It visualizes every token on
the UTF-8 bytes it covers and lays out whole Unicode blocks by byte prefix,
so that users can see which characters a tokenizer stores whole and how it
splits the rest. Applying it to eight widely used tokenizers, we find that
coverage differs sharply across tokenizers and character sets, and that the
byte layout of a block, which the tool makes visible, matters for byte-level
language models.
We envision that \tool{} will inspire further tokenizer research across efficiency, fairness, and multi-linguality.

\noindent Our contributions are threefold:
\begin{itemize}
  \item We present \tool{} (\S\ref{sec:system}), a tool that shows how a
        tokenizer's vocabulary represents each Unicode block at the byte
        level. It ships with eight tokenizers and accepts
        any Hugging Face \texttt{tokenizer.json}.
  \item Enabled by \tool{}, we audit eight tokenizers on eleven scripts and emoji
        (\S\ref{sec:coverage}, \S\ref{sec:premium}). We reveal that coverage follows
        language priorities more than vocabulary size: Llama~3.1 stores
        55.5\% of Devanagari but 6.2\% of Bengali. Separating the cost of
        UTF-8 from the cost of the vocabulary shows that cl100k adds to the
        extra bytes of non-Latin scripts, while o200k absorbs them.
  \item We study potential improvement by reordering the byte layout through a case study of Han (\S\ref{sec:reorder}). We find that for small byte-level language
        models, reordering
        the block by \textit{frequency} or by \textit{character structure} lowers bits per
        character and improves segmentation.
\end{itemize}

\section{Related Work}
\label{sec:related}

\paragraph{Tokenization disparities.}
The same content can differ in tokenized length by up to 15$\times$ across
languages~\citep{petrov2023language}, which makes commercial APIs more
expensive for speakers of many languages~\citep{ahia-etal-2023-languages, occhini2026artificial}.
How well a vocabulary covers a language also affects downstream
tasks~\citep{rust-etal-2021-good, limisiewicz-etal-2023-tokenization}, and
\citet{arnett-etal-2024-bit} find a similar disparity in UTF-8 bytes. These studies count tokens or bytes on corpora, while we start from the
vocabulary.

\paragraph{Tokenizer evaluation tools.}
Table~\ref{tab:tools} compares \tool{} with existing tools.
TokCollate~\citep{varis-etal-2026-tokcollate},
TokEval~\citep{meister2026tokevaltokenizerevaluationsuite}, and
Qtok~\citep{chelombitko2024qtokcomprehensiveframeworkevaluating} report
aggregate statistics over a corpus or a vocabulary, and viewers such as
tiktokenizer\footnote{\url{https://tiktokenizer.vercel.app}}, built on
tiktoken~\citep{tiktoken}, show how one input string is segmented. None of
them shows which characters of a script a vocabulary covers or the bytes of
its fragments. \tool{} does not compute corpus-level metrics and is meant to
be used alongside these suites.

\paragraph{Vocabulary-level analysis.}
Previous works study tokenizers through their
vocabularies. \citet{land-bartolo-2024-fishing} detect under-trained
``glitch'' tokens, and \citet{hayase2024data} infer the language mixture of
a tokenizer's training data from its list of BPE merges. We focus instead on
how each script's characters are represented at the byte level. Byte- and
character-level models~\citep{xue-etal-2022-byt5, clark-etal-2022-canine}
and length-balanced encodings~\citep{limisiewicz-etal-2024-myte} avoid
subword vocabularies altogether. Our interface follows browser-based
analysis tools such as LIT~\citep{tenney-etal-2020-language}.

\begin{table}[t]
\centering\small
\setlength{\tabcolsep}{3.5pt}
\renewcommand{\arraystretch}{1.1}
\begin{tabular}{l ccc cc}
\toprule
 & \multicolumn{3}{c}{General} & \multicolumn{2}{c}{Vocabulary} \\
\cmidrule(lr){2-4}\cmidrule(lr){5-6}
Tool & Web & Multi & Corpus & Chars & Bytes \\
\midrule
tiktokenizer & \yes & \no  & \no  & \no  & \no \\
TokEval      & \no  & \yes & \yes & \no  & \no \\
Qtok         & \no  & \yes & \no  & \no  & \no \\
TokCollate   & \yes & \yes & \yes & \no  & \no \\
\midrule
\textbf{\tool{} (ours)} & \yes & \yes & \no & \yes & \yes \\
\bottomrule
\end{tabular}
\caption{Comparison with existing tools. Web: interactive interface in the
browser. Multi: compares several tokenizers. Corpus: aggregate metrics over a
corpus, such as fertility or R\'enyi efficiency. Chars: shows which
characters of a script are whole tokens. Bytes: shows the bytes of each
token and fragment. Qtok classifies vocabulary tokens by script but does not
report character coverage.}
\label{tab:tools}
\end{table}

\begin{table}[t]
\centering
\small
\setlength{\tabcolsep}{3pt}
\begin{tabular}{@{}l l l l@{}}
\toprule
\textbf{Bytes} & \textbf{Character type} & \textbf{Languages} & \textbf{Examples} \\
\midrule
1 & ASCII & English, code & A\ex z\ex 7\ex @ \\
\midrule
\multirow{5}{*}{2} & Latin-ext & French, Polish & {\notoserif é\ex ñ\ex ß\ex ł\ex ő} \\
 & Greek    & Greek & {\notoserif α\ex β\ex λ\ex Ω} \\
 & Cyrillic & Russian, Ukrainian & {\notoserif д\ex ж\ex  Я} \\
 & Hebrew   & Hebrew, Yiddish & {\hebrfont א\ex ב\ex ש} \\
 & Arabic   & Arabic, Persian & {\arabfont ب\ex ع\ex ك\ex پ} \\
\midrule
\multirow{7}{*}{3} & Devanagari & Hindi, Nepali & {\devafont क\ex अ\ex ह\ex ञ} \\
 & Bengali    & Bengali, Assamese & {\bengfont ক\ex অ\ex ঝ\ex হ} \\
 & Thai       & Thai & {\thaifont ก\ex ข\ex อ\ex ฮ} \\
 & Latin-ext add. & Vietnamese & {\notoserif ệ\ex ầ\ex ữ\ex ạ} \\
 & Kana       & Japanese & \zh{あ\ex の\ex カ\ex ン} \\
 & Han        & Chinese, Japanese & \zh{今\ex 天\ex 的\ex 龘} \\
 & Hangul     & Korean & {\korfont 한\ex 국\ex 어\ex 가} \\
\midrule
\multirow{2}{*}{4} & Emoji & -- & \emo{joy}{1f602}\ex\emo{party}{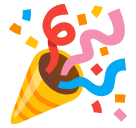}\ex\emo{fire}{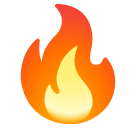}\ex\emo{tear}{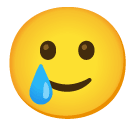} \\
  & Han Ext.\ B & Chinese (rare) & {\extbfont 𠮷\ex 𩸽\ex 𠀋} \\
\midrule
 & & \textbf{Code points, bytes} & \\
\cmidrule(lr){3-3}
\multirow{4}{*}{Multi} & Skin tone & 2, 8 & \emo{thumbs}{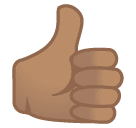}\ex\emo{wave}{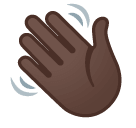} \\
 & Flag & 2, 8 & \emoji{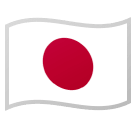}\ex\emoji{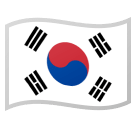}\ex\emoji{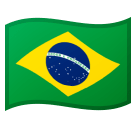} \\
 & Keycap & 3, 7 & \emoji{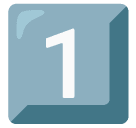} \\
 & ZWJ sequence & 4--5, 13--18 & \emoji{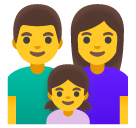}\ex\emoji{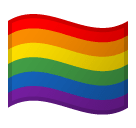}\ex\emoji{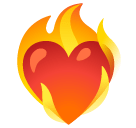} \\
\bottomrule
\end{tabular}
\caption{Character types discussed in this paper, by the number of UTF-8
bytes per character. Devanagari, Bengali, and Thai all begin with the lead
byte \texttt{E0}, and every Hangul syllable begins with one of
\texttt{EA}--\texttt{ED}. A displayed emoji can combine several code points; the examples here take up to 18 bytes.}
\label{tab:utf8}
\end{table}
\section{\tool{}}
\label{sec:system}

\tool{} is a browser-based tool, released under the MIT license, to inspect how tokenizers split
text at the byte level and which characters their vocabularies keep whole.
It ships with the eight tokenizers analyzed in Section~\ref{sec:analysis}
and accepts any other Hugging Face \texttt{tokenizer.json} (Appendix~\ref{sec:impl}). It is meant for
researchers who study tokenization across languages, for practitioners who
choose or extend a tokenizer for a new language or script, and for teaching
how BBPE works.
\subsection{Preliminaries}

\paragraph{Unicode and UTF-8.}
Unicode assigns each character a code point in U+0000--10FFFF, and UTF-8
encodes each code point as one to four bytes. ASCII takes one byte, Greek
letters take two, most other scripts such as Han take three, and emoji and
rare Han extensions take four. Emoji made of several code points (flags,
skin-tone modifiers, and ZWJ sequences) reach up to 18 bytes
(Table~\ref{tab:utf8}). 

\paragraph{Bytes and tokenizers.}

Most modern LLMs\footnote{The exception is SentencePiece with byte
fallback~\citep{kudo-richardson-2018-sentencepiece}, which learns subwords
aligned to characters and splits uncovered characters into single-byte tokens
(\texttt{<0x80>}--\texttt{<0xFF>}).} operate on UTF-8 bytes through BBPE~\citep{sennrich-etal-2016-neural, radford2019language, wang2019neuralmachinetranslationbytelevel}. It
starts from all 256 byte values and iteratively merges frequent adjacent byte
pairs without enforcing character boundaries: frequent multi-byte characters
merge into whole tokens, while rarer ones remain split into byte fragments
(often a two-byte prefix plus a final byte) or cross-boundary pieces.

\paragraph{Vocabulary coverage.}
\label{sec:coverage-def}

A token is a \emph{whole token} if its UTF-8 byte sequence decodes to one
or more complete characters, and a \emph{byte fragment} otherwise (i.e., it
starts or ends mid-character). A character is \emph{covered} by a vocabulary if
its UTF-8 encoding appears directly as a token; otherwise, the tokenizer must
spell it with fragments. For a set of characters, such as a Unicode block or a
list of common characters, the \emph{whole-token rate} is the share of
characters that are covered. For an uncovered character we also record its split pattern, the byte lengths
of its pieces, e.g., 2+1 or 1+1+1 for a three-byte character.

\subsection{Interface}
\label{sec:interface}

\begin{figure*}[t]
  \centering
  \includegraphics[width=\textwidth]{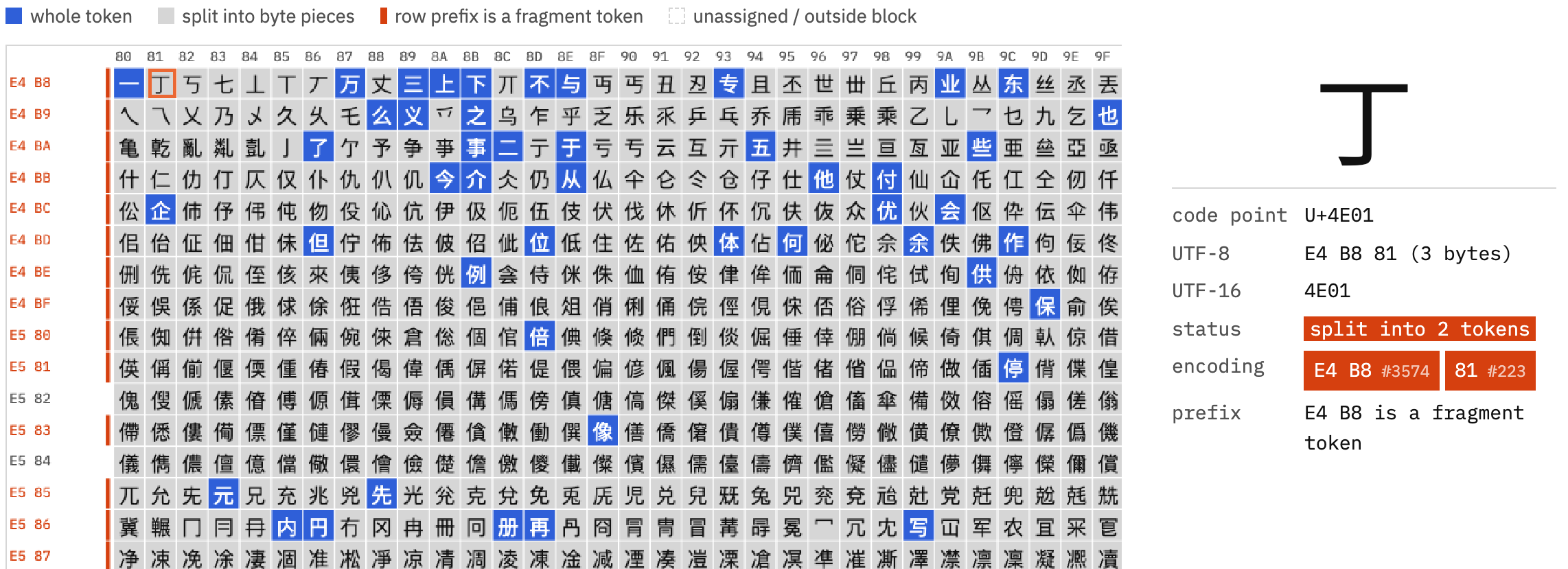}
  \caption{The byte map of \tool{} for cl100k on the Han block (32 of
  64 columns and the first 16 of 328 rows shown). Each row is a two-byte
  prefix and each column a final byte; blue cells are characters stored as
  whole tokens, and a red mark before a row means that the prefix itself is a
  fragment token. Hovering \zh{丁} (U+4E01, outlined) shows that it is encoded
  as \texttt{E4~B8}\,+\,\texttt{81}.}
  \label{fig:bytemap}
\end{figure*}

\begin{figure}[t]
  \centering
  \includegraphics[width=\columnwidth]{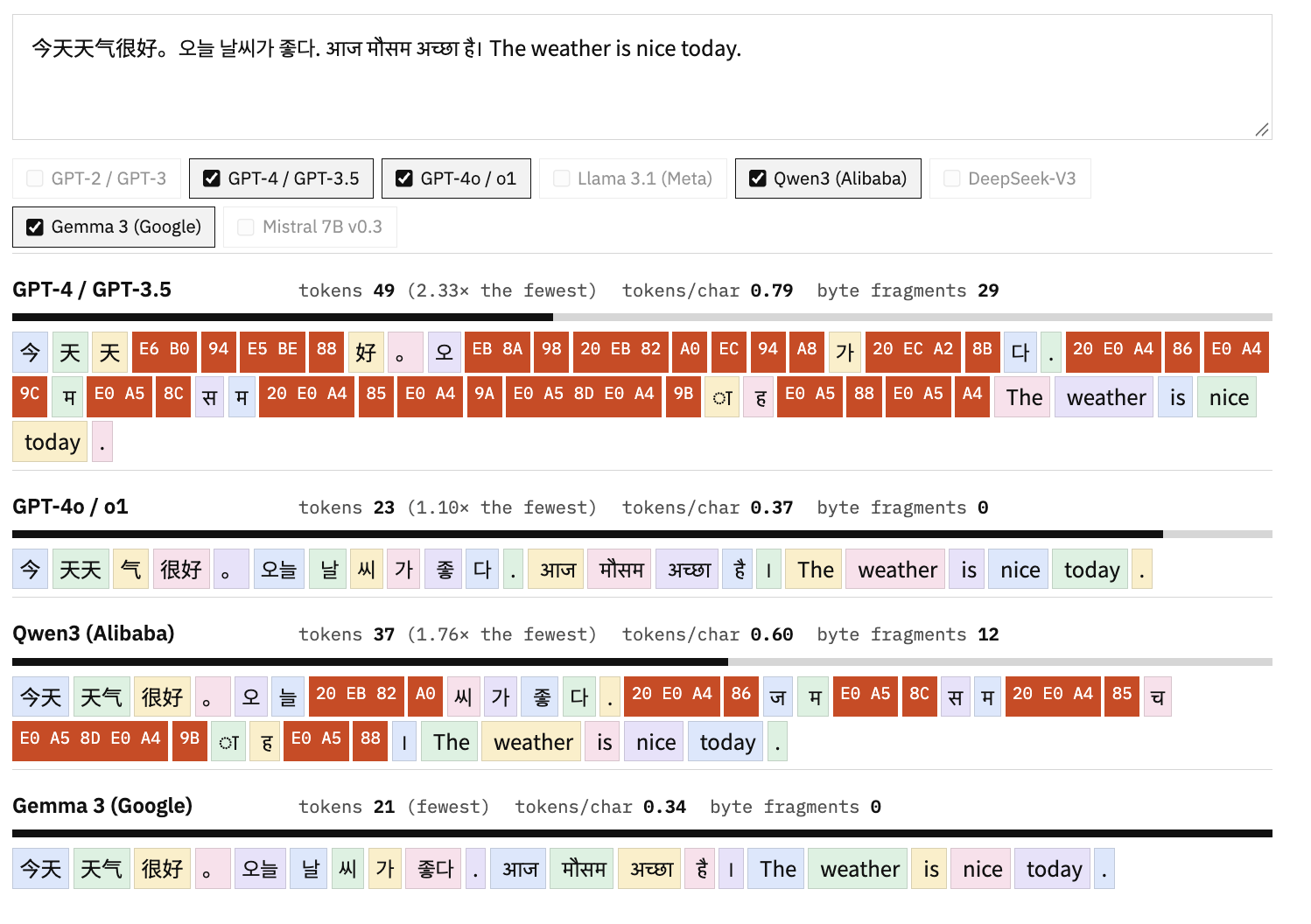}
  \caption{The Compare view of \tool{} on one sentence in Chinese,
  Korean, Hindi, and English. Orange chips are byte fragments labeled
  with their bytes. GPT-4 needs 49 tokens, 29 of them fragments, while GPT-4o
  and Gemma~3 need 23 and 21 tokens with none.}
  \label{fig:compare}
\end{figure}

The interface has four views. The\textit{ byte map} and the \textit{coverage view} show what
a vocabulary contains, and the \textit{tokenize} and \textit{compare views} show how it is
applied to a given text (Figures~\ref{fig:bytemap} and~\ref{fig:compare}).
The tokenizer is selected once at the top of the page, and the current
tokenizer, view, and block are stored in the URL, so any state can be
shared as a link.

\paragraph{Byte map.}
This view lays out a Unicode block by its UTF-8 structure
(Figure~\ref{fig:bytemap}). For a three-byte script, each row is a two-byte
prefix (e.g., \texttt{E4~B8}) and its 64 columns are the possible final bytes
\texttt{80}--\texttt{BF}, so a row holds 64 consecutive code points. A cell is
blue when its character is a whole token, and a red mark before a row means
that the prefix itself is a fragment token. This mark tells users how the
uncovered characters of the row are split: when the prefix is in the
vocabulary they are encoded as 2+1, and when it is not they are broken into
smaller pieces. Hovering a cell opens a panel with the code point, its UTF-8
and UTF-16 encodings, and the tokens that encode it together with their ids.
For cl100k on the Han block (U+4E00--9FFF), the map shows that 549 of 20,992 characters (2.6\%) are whole tokens. Encoding each character in isolation takes 2.36 tokens on average. The red marks show that the two-byte prefix is a fragment token in 200 of the block's 328 rows.

\paragraph{Tokenize view.}
For a single tokenizer, this view segments any input into chips that show
each token's text, id, and bytes,  with counts of characters, bytes,
tokens, and tokens per character. Below the input, the vocabulary is grouped
by script and can be browsed by merge rank or by length, and clicking a token
replays the merges that produced it.

\paragraph{Coverage view.}
This view puts the whole-token rate of every script and tokenizer in one
table. The table can also show the rate over the 1{,}000 most frequent
characters of a script or the average number of tokens per character, and
it can be downloaded as a CSV file. Selecting a script shows its characters
in a grid ordered by frequency, where blue cells are whole tokens and the
other colors mark the split pattern. Hovering over a cell shows the
character's rank, share of text, bytes, and pieces. For cl100k on Han, 512
of the 1{,}000 most frequent characters are split, 473 of them as 2+1, and
the most frequent one is \zh{斯}, at rank 44.

\paragraph{Compare view.}
Users type a text once and see how up to four tokenizers segment it, one row
per tokenizer (Figure~\ref{fig:compare}). Tokens appear as chips in text
order, with byte fragments shown in orange and labeled by their bytes. Each
row reports the number of tokens, its ratio to the shortest segmentation,
tokens per character, and the number of byte fragments. In the figure,
GPT-4 spells most Korean and Hindi characters byte by byte, Qwen3 covers
Chinese but still splits Hindi, and Gemma~3 needs no fragments. Fragments
such as \texttt{20~E0~A4} also show that merges can cross character
boundaries, here joining a space with the first two bytes of the following
character.

\section{Analysis}
\label{sec:analysis}
\subsection{Coverage Across Scripts and Tokenizers}
\label{sec:coverage}

We analyzed eight tokenizers. Three are OpenAI encodings distributed through
\texttt{tiktoken}%
: r50k, introduced with
GPT-2~\citep{radford2019language}; cl100k, used by
GPT-4~\citep{openai2024gpt4technicalreport}; and o200k, used by
GPT-4o~\citep{openai2024gpt4ocard}. The other five come with open-weight
models: Llama~3.1~\citep{grattafiori2024llama3herdmodels},
Qwen3~\citep{yang2025qwen3technicalreport},
DeepSeek-V3~\citep{deepseekai2025deepseekv3technicalreport},
Gemma~3~\citep{gemmateam2025gemma3technicalreport}, and
Mistral~v0.3~\citep{jiang2023mistral7b}.
Gemma~3 and Mistral~v0.3 use SentencePiece~\citep{kudo-richardson-2018-sentencepiece} with
byte fallback: a character missing from the vocabulary is split into its UTF-8
bytes rather than mapped to an unknown token. The other six use BBPE~\citep{sennrich-etal-2016-neural,wang2019neuralmachinetranslationbytelevel},
which merges over raw bytes, so every input can be encoded.

\begin{figure}[t]
  \centering
  \includegraphics[width=0.92\columnwidth]{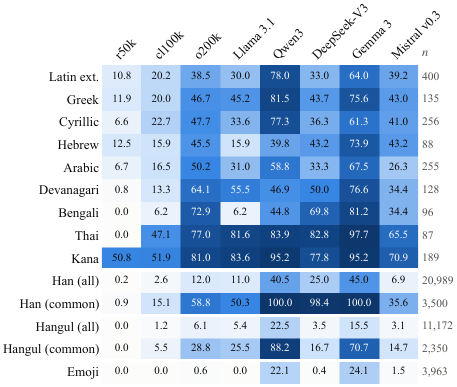}
  \caption{Whole-token rate (\%). $n$ is the
  number of characters (for emoji, fully-qualified sequences). Han (common):
  the 3,500 level-1 characters of the \emph{Table of General Standard Chinese
  Characters}; Hangul (common): the 2,350 syllables of KS~X~1001.}
  \label{fig:coverage}
\end{figure}

Figure~\ref{fig:coverage} shows how quickly coverage has grown across tokenizer
generations: r50k stores no Bengali, Thai, or Hangul character and under 1\% of common
Han, while o200k covers 38.5--81.0\% of every small script. Coverage also depends more on
the languages a developer prioritizes than on the size of the vocabulary.
Llama~3.1, for example, covers 55.5\% of Devanagari but only 6.2\% of Bengali.
Large three-byte blocks and emoji remain the weakest points for every tokenizer.

For Chinese, cl100k stores only 549 Han characters and 15.1\% of the 3,500
common ones, and its coverage falls from 95.0\% of the 100 most frequent
characters to 48.8\% of the top 1,000. o200k and Llama~3.1 cover 58.8\% and
50.3\% of the common set, and Qwen3 and Gemma~3 cover all of it. In
BBPE an uncovered character is usually split into a two-byte
prefix and a final byte, so the 64 characters that share a prefix differ
only in their last byte, and Unicode order decides which characters these
are.

Hangul syllables also take three bytes but are covered less well. o200k
stores 28.8\% of the 2,350 common syllables, and DeepSeek-V3 stores 16.7\%
although it covers 98.4\% of common Han. The byte structure does not help
here, because a syllable's code point is U+AC00\,+\,$588L + 28V + T$ and the
64 syllables under one prefix cut across initials, vowels, and finals.

\begin{figure}[t]
  \centering
  \includegraphics[width=\columnwidth]{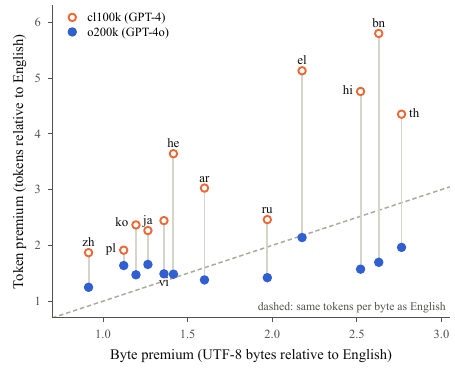}
  \caption{Byte premium and token premium on FLORES-200 devtest: bytes and
  tokens relative to English for the same 1{,}012 sentences. Each line joins
  cl100k and o200k for one language. On the dashed line a language takes as
  many tokens per byte as English.}
  \label{fig:premium}
\end{figure}
\subsection{The Cost of UTF-8-Based Tokenization}
\label{sec:premium}

To separate the cost of the encoding from the cost of the vocabulary, we use
two measures on the parallel sentences of FLORES-200~\citep{nllb2022}:
the \emph{byte premium}~\citep{arnett-etal-2024-bit}, a language's UTF-8 byte
count relative to English for the same content, and the \emph{token
premium}~\citep{petrov2023language}, the corresponding ratio of token counts. Hindi, Bengali, and Thai need about 2.6 times
the bytes of English. The number of tokens is the number of bytes times the
tokens per byte, so the cost of the encoding can be separated from the cost
of the vocabulary (Figure~\ref{fig:premium}). cl100k lies above the
dashed line for every language. It spends more tokens per byte than it does on
English and so adds to the cost of UTF-8, and Bengali ends at 5.8 times the
English token count. o200k moves the languages with the largest byte
premiums below the dashed line, which means its merges absorb the extra bytes.
The remaining gaps follow the coverage of \S\ref{sec:coverage}. Hindi and
Bengali have almost the same byte premium, but Llama~3.1 covers 55.5\% of
Devanagari and 6.2\% of Bengali, and it needs 2.5 and 5.8 times the English
token count for them (Table~\ref{tab:premium-all}).

\subsection{Reordering the Byte Map}
\label{sec:reorder}
The byte premium concerns how many bytes a character takes. The encoding
also fixes which bytes it takes, and this second choice can be changed
without changing any length. For a Han character, the lead byte selects a
region of 4{,}096 code points, the second byte one of its 64 rows, and the
final byte one cell in that row. A byte-level model therefore predicts a
character in three steps, $P(c)=P(b_1)\,P(b_2\mid b_1)\,P(b_3\mid b_1 b_2)$,
and the two-byte prefix acts as a class of 64 characters. Which characters
share a class is fixed by the Unicode order of the block, which sorts by
radical and stroke count for dictionary lookup. We ask whether a layout
chosen for the model works better, as an example of a design question that
the byte map raises. Earlier work adds radicals, components, glyphs, or
pinyin as model
inputs~\citep{li-etal-2015-component, yu-etal-2017-joint, sun-etal-2021-chinesebert},
re-encodes characters as glyph or pronunciation
sequences~\citep{si-etal-2023-sub, zheng2026latinized}, or uses character components to
correct splitting errors~\citep{liang2024hybrid}. We change only which
characters share a byte prefix.

\paragraph{Layouts.}
A layout is a permutation $\pi$ of the code points U+4E00--9FFF, applied to
the text before UTF-8 encoding. Because $\pi$ is a bijection within one
block, every character keeps its three bytes and every byte stream has the
same length, so the text, model, and training budget are identical across
layouts and only the byte map changes. We compare Unicode and random
permutations with five layouts built from explicit rules. Each rule sorts
the 10{,}754 Han characters attested in a held-out split of Chinese
Wikipedia, which then occupy the first code points of the block; unattested
characters follow in Unicode order. \emph{Frequency} sorts by corpus
frequency. \emph{Pinyin} sorts by Mandarin reading, so homophones share a
row. \emph{Radical+phonetic} keeps the radical as the first key, as Unicode
does, but then groups characters by their phonetic component, which we
extract from IDS decompositions (e.g., \zh{河 柯 何} share
\zh{可}). \emph{Radical+pinyin} sorts by radical and then by reading.
\emph{Brown clusters} are classes of exactly 64 characters learned from
the left and right neighbors of each character, in the spirit of
\citet{brown-etal-1992-class}.
Appendix~\ref{app:reorder} gives the full construction, and
Figure~\ref{fig:layouts} there shows one row of the block under five layouts.

\paragraph{Models.}
For each layout we train six byte-level Transformer LMs (11M parameters,
6 layers, $d=384$, 512-byte context) on 50M characters of Chinese Wikipedia
for 15k steps, and evaluate bits per character (BPC) on 2M held-out
characters. We then fine-tune each model with causal attention on word
segmentation and joint segmentation and POS tagging (UD Chinese GSDSimp; \citealp{nivre-etal-2020-universal}) and
on MSRA NER~\citep{levow-2006-third}, reading each character's label off the hidden state of its final
byte.

\paragraph{Results.}
Table~\ref{tab:reorder} compares the layouts. On BPC the random layout is
the worst and Unicode the second worst, and every rule-based layout is
lower. Frequency is the best, 0.048 below Unicode, against a standard
error of at most 0.011. Brown clusters stay within this error of Unicode
although they also list attested characters first, so the grouping rule
matters and not only the position of attested characters. Rare characters
give a different ranking. Only the two layouts that keep the radical as
the first key improve on Unicode there, while frequency and pinyin are
slightly worse. Downstream, the gains are largest for word
segmentation, where every rule-based layout beats Unicode and frequency
gains 1.5 F1. POS tagging shows the same pattern with a gain of 1.0, and
NER varies by only one point with no clear order. Averaged over the three
tasks, every rule-based layout is above Unicode and the random layout is
the lowest. Frequency has the best scores overall, and radical+phonetic
is close behind and is also better on rare characters. With larger models no layout clearly improves on Unicode, and frequency falls
behind (Table~\ref{tab:gpt2-reorder}).

\begin{table}[t]
\centering\small
\setlength{\tabcolsep}{4pt}
\begin{tabular}{@{}lcccccc@{}}
\toprule
Layout & BPC & Rare & Seg & POS & NER & Avg \\
\midrule
Random           & 4.015 & 12.42 & 84.4 & 71.7 & 47.8 & 68.0 \\
Unicode          & 3.982 & 12.05 & 84.3 & 72.3 & 48.1 & 68.2 \\
Brown clusters   & 3.977 & 12.16 & 84.9 & 72.3 & 47.9 & 68.4 \\
Pinyin           & 3.960 & 12.18 & 85.5 & 72.6 & 47.6 & 68.6 \\
Radical+phonetic & 3.950 & 11.98 & 85.7 & 72.8 & 48.4 & 69.0 \\
Radical+pinyin   & 3.942 & \textbf{11.91} & 85.6 & 72.7 & 48.4 & 68.9 \\
Frequency        & \textbf{3.934} & 12.09 & \textbf{85.8} & \textbf{73.3} & \textbf{48.6} & \textbf{69.2} \\
\bottomrule
\end{tabular}
\caption{Byte-level LMs with different byte maps of the Han block (mean of
six seeds). BPC on held-out Wikipedia (standard error $\le 0.011$); Rare: BPC
on Han characters outside the 3{,}500 most frequent. Seg: word segmentation
F1; POS: joint segmentation and POS F1; NER: entity F1; Avg: mean of the
three.}
\label{tab:reorder}
\end{table}

\section{Conclusion}

\tool{} presents tokenizer vocabularies the way the model receives text, as
UTF-8 bytes. Our audit of eight tokenizers shows that coverage has grown
quickly but unevenly, and that it separates vocabularies that add to the extra
bytes UTF-8 gives to non-Latin scripts from those that absorb them. The byte view also raises
a design question that is usually left implicit. Unicode order decides which
characters share a byte prefix, and a layout chosen for the model helps
small byte-level models. The tool accepts any Hugging Face tokenizer, so the
same analysis can be repeated for new vocabularies.

\section*{Limitations}
Whole-token coverage is measured on characters encoded alone and does not
by itself measure model quality. The layout experiments use only Chinese
and small models, and their gains are small. We evaluate the tool through
this analysis and against reference implementations, and have not yet run
a user study.

\section*{Ethics Statement}
The tool reads only publicly released tokenizer files and processes all
text in the user's browser, so no input text leaves the device. The site
records only anonymous page-visit statistics. Our experiments use
public datasets (FLORES-200, Chinese Wikipedia, UD Chinese GSDSimp, and MSRA NER).

\section*{Acknowledgements}
The authors designed the tool, the audit, and the experiments, and are
responsible for all results and claims in this paper. Claude Code
(Anthropic) was used as a coding and writing assistant for parts of the
interface, the analysis and plotting scripts, and the editing of the text.

\bibliography{references}

\clearpage
\appendix
\section{Implementation and Correctness of \tool{}}
\label{sec:impl}

\tool{} is a static web application hosted on GitHub Pages, and its code is
released under the MIT
license.\footnote{\url{https://github.com/tofu-tokenizer-map/tofu-tokenizer-map.github.io}}
All tokenization runs client-side in JavaScript, so no text leaves the user's
browser. The OpenAI vocabularies and merge ranks come from \texttt{tiktoken},
and the other tokenizers are loaded from their released
\texttt{tokenizer.json} files. We compared the browser encoder with
reference encoders on test strings that cover the scripts of
Table~\ref{tab:utf8}, emoji sequences, code, whitespace, and special tokens:
5 strings for the OpenAI encodings, against the \texttt{gpt-tokenizer} port
of \texttt{tiktoken}, and 31 strings for the other five, against Hugging Face
\texttt{tokenizers}. The token sequences are identical for all eight
tokenizers. The whole-token status of every assigned character in the byte
map is also checked against Hugging Face \texttt{tokenizers} or, for the
OpenAI encodings, against an independent BPE implementation.

\section{Byte-Map Experiments}
\label{app:reorder}

\begin{figure*}[t]
  \centering
  \includegraphics[width=\textwidth]{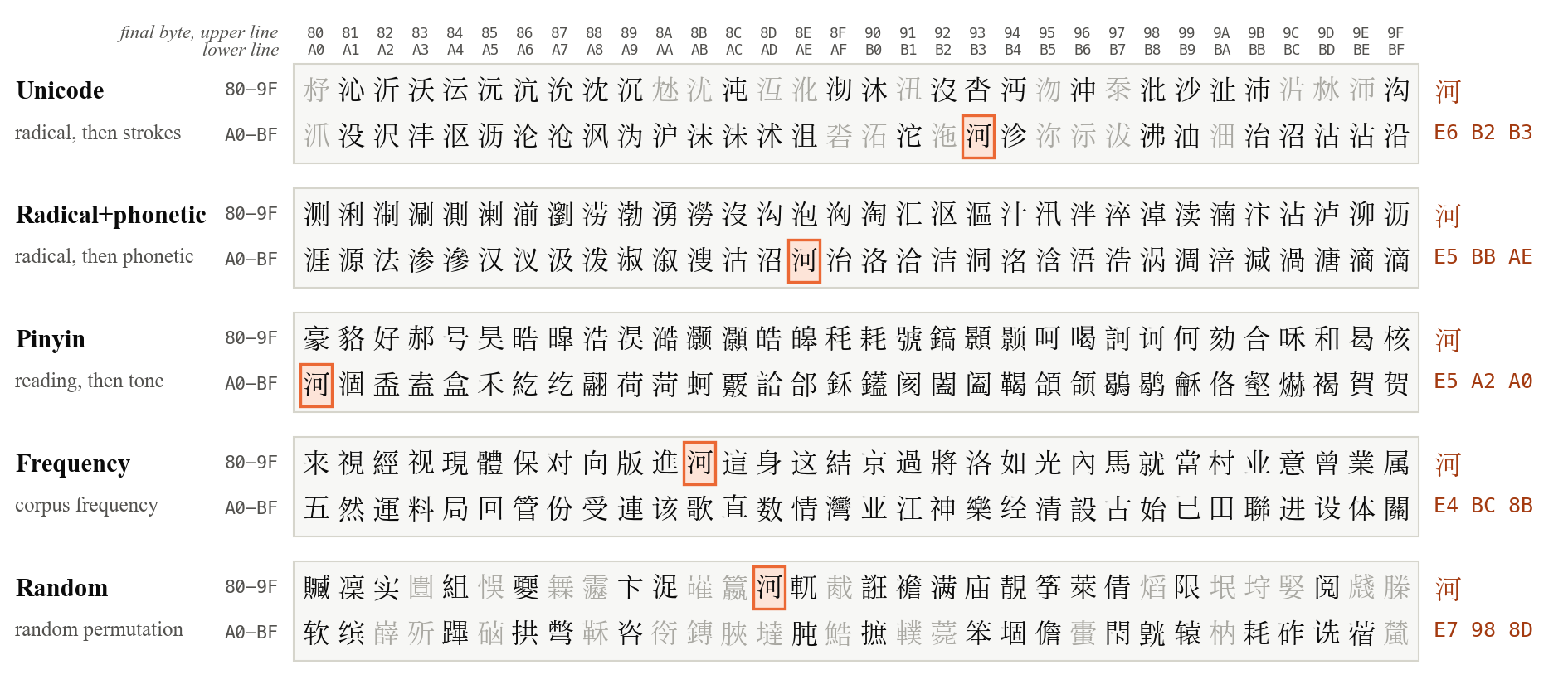}
  \caption{The 64 characters that share a two-byte prefix with \zh{河} under
  five byte maps of U+4E00--9FFF. Each panel is one row of the byte map, drawn
  as two lines (final bytes \texttt{80}--\texttt{9F} and
  \texttt{A0}--\texttt{BF}), with the full bytes of \zh{河} on the right.
  Unicode groups the row by radical (\zh{氵}); radical+phonetic keeps the
  radical and groups by phonetic component (\zh{沽 沼 河 治 洛}); pinyin
  groups by reading (\emph{h\'ao}, \emph{h\'e}); frequency by corpus rank; a
  random map mixes unrelated characters. Characters in gray do not occur in
  the Wikipedia split used to build the layouts.}
  \label{fig:layouts}
\end{figure*}

\paragraph{Data.}
We split Chinese Wikipedia by article into a training set (46{,}454
articles, 50M characters), a test set (1{,}856 articles, 2M characters), and
a disjoint \emph{order} split (27{,}609 articles, 30M characters). The order
split is used only to rank characters and to build Brown clusters. It
contains 10{,}754 distinct characters of U+4E00--9FFF; we call them attested.
Frequency buckets for evaluation (top 500, ranks 500--3{,}500, rare) are also
taken from this split.

\paragraph{Layout construction.}
Every rule-based layout lists the attested characters in a rule-specific
order and appends the remaining code points in Unicode order; the $i$-th
character of this list is mapped to the $i$-th code point of the block. The
random layouts permute the whole block with a fixed seed. Sort keys, from
first to last:
\begin{itemize}
\item \emph{Frequency}: count in the order split (descending).
\item \emph{Pinyin}: first reading in Unihan \texttt{kMandarin} without tone,
  tone (1--5), Kangxi radical and residual strokes from
  \texttt{kRSUnicode}, code point. Characters without a reading come last.
\item \emph{Radical+phonetic}: radical; whether a phonetic component was
  found; the phonetic component; residual strokes; code point. We parse the
  first IDS of each character from the CHISE/cjkvi-ids data. If exactly one
  top-level component matches the character's radical or one of its
  positional variants (e.g., \zh{氵} for \zh{水}, \zh{扌} for \zh{手}), the
  remaining components form the phonetic.
\item \emph{Radical+pinyin}: radical, syllable, tone, residual strokes, code
  point.
\item \emph{Brown clusters}: each character $w$ is represented by counts of
  its left and right neighbors in the order split, over the 4{,}000 most
  frequent characters plus an \textsc{other} symbol. We minimize
  $\sum_w N(w)\,\mathrm{CE}\!\left(p(\cdot\mid w),\,q(\cdot\mid
  k(w))\right)$ under the constraint that every class holds exactly 64
  characters, with a capacity-constrained KL $k$-means (40 iterations from a
  random initialization). Classes are ordered by a greedy nearest-neighbor
  tour under the Hellinger distance, and characters within a class keep
  code-point order.
\end{itemize}

\begin{figure}[t]
  \centering
  \includegraphics[width=\columnwidth]{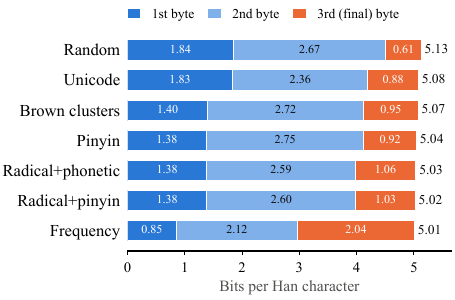}
  \caption{Bits a byte-level LM spends on each UTF-8 byte of a Han character
  under different byte maps of U+4E00--9FFF (11M parameters, mean of six
  seeds). Totals on the right.}
  \label{fig:reorder}
\end{figure}

\paragraph{Small models.}
Decoder-only Transformer with 6 layers, $d=384$, 6 heads, and a 512-byte
context over a 256-symbol byte vocabulary (11M parameters). AdamW
($\beta=(0.9,0.95)$, weight decay 0.1), peak learning rate $10^{-3}$, 500
warm-up steps followed by cosine decay to 10\%, gradient clipping at 1.0,
batch of 64 windows, 15k steps, bf16. Windows are sampled with a fixed
generator, so every layout and seed sees the same training text. BPC is
computed on the test set with sliding windows of stride 256, so every byte
is scored once with at least 256 bytes of context. The bits spent on each of the three bytes are averaged over Han characters
in the test set (Figure~\ref{fig:reorder}).

\paragraph{Fine-tuning.}
We keep causal attention, as bidirectional attention destabilized
fine-tuning of byte-level models. Each character is represented by the
hidden state of its final byte and classified with a linear layer. Tasks:
word segmentation with BMES tags (word F1) and joint segmentation and UPOS
tagging (word--tag F1) on UD Chinese GSDSimp, and MSRA NER with BIO tags
(entity F1, with the last 5\% of the training set as development data).
AdamW, learning rate $3\times10^{-4}$, batch 32, linear warm-up over 10\%
of steps and linear decay, 10 epochs for UD and 3 for NER. We report test
scores at the epoch with the best development score. 

\paragraph{GPT-2 small.}
To test whether the effect persists at a larger scale, we train GPT-2 small
models (12 layers, $d=768$, 12 heads, 1{,}024-token context, tied
embeddings, GPT-2 initialization) on one epoch of the full Chinese Wikipedia
(763k articles, 945M characters, 2.37B bytes), either on bytes (86M
parameters) or on a BBPE with 8k merges trained separately for
each layout (92M parameters). AdamW with peak learning rate
$6\times10^{-4}$, 700 warm-up steps, cosine decay, effective batch of 256
sequences. Table~\ref{tab:gpt2-reorder} reports BPC; for BPE models, the
bits of each token are counted over the characters it covers.

\begin{table}[h]
\centering\small
\begin{tabular}{@{}lcccc@{}}
\toprule
 & \multicolumn{2}{c}{Bytes} & \multicolumn{2}{c}{BPE-8k} \\
\cmidrule(lr){2-3}\cmidrule(l){4-5}
Layout & BPC & Rare & BPC & Rare \\
\midrule
Random           & 3.006 & 8.84 & 2.947 & 8.63 \\
Unicode          & 2.982 & 8.58 & \textbf{2.922} & 8.39 \\
Brown clusters   & 3.011 & 8.80 & 3.021 & 8.71 \\
Pinyin           & \textbf{2.969} & 8.60 & 2.942 & 8.41 \\
Radical+phonetic & 2.981 & \textbf{8.57} & 2.923 & \textbf{8.31} \\
Frequency        & 3.023 & 8.78 & 2.976 & 8.44 \\
\bottomrule
\end{tabular}
\caption{GPT-2 small trained on all of Chinese Wikipedia with different byte
maps.}
\label{tab:gpt2-reorder}
\end{table}

\begin{table}[h]
\centering\footnotesize
\setlength{\tabcolsep}{2.5pt}
\begin{tabular}{l rrrrrrrr}
\toprule
 & zh & he & ar & ru & el & hi & bn & th \\
\midrule
Byte premium & 0.91 & 1.39 & 1.60 & 1.97 & 2.18 & 2.55 & 2.61 & 2.76 \\
\midrule
r50k         & 3.15 & 4.35 & 4.36 & 5.68 & 6.52 & 7.41 & 9.56 & 8.99 \\
cl100k       & 1.87 & 3.64 & 3.03 & 2.46 & 5.13 & 4.76 & 5.80 & 4.35 \\
o200k        & 1.25 & 1.48 & 1.38 & 1.42 & 2.14 & 1.57 & 1.70 & 1.96 \\
Llama 3.1    & 1.28 & 3.64 & 1.65 & 1.62 & 2.24 & 2.52 & 5.76 & 2.19 \\
Qwen3        & 1.00 & 1.47 & 1.63 & 1.75 & 4.91 & 4.42 & 5.03 & 2.55 \\
DeepSeek-V3  & 0.94 & 1.77 & 1.62 & 1.58 & 2.69 & 2.80 & 2.02 & 1.78 \\
Gemma 3      & 1.08 & 1.73 & 1.47 & 1.37 & 2.19 & 1.31 & 1.21 & 1.61 \\
Mistral v0.3 & 1.58 & 3.38 & 3.44 & 1.85 & 5.22 & 4.52 & 4.87 & 4.20 \\
\bottomrule
\end{tabular}
\caption{Byte premium and token premium on FLORES-200 devtest, relative to
English, for eight languages. The first row is the same for every tokenizer;
the other rows give the token premium.}
\label{tab:premium-all}
\end{table}

\end{document}